\pdfoutput=1
\documentclass[10pt,twocolumn,letterpaper]{article}
\usepackage[T1]{fontenc}
\usepackage[pagenumbers]{cvpr}
\usepackage{booktabs,graphicx,amsmath,amssymb,array}
\definecolor{cvprblue}{rgb}{0.21,0.49,0.74}
\usepackage[pagebackref,breaklinks,colorlinks,allcolors=cvprblue,pdftitle={Vision at the Edge of Compression},pdfauthor={Maximilian Kalcher}]{hyperref}
\makeatletter\renewcommand\paragraph{\@startsection{paragraph}{4}{\z@}{.6\baselineskip \@plus 1pt}{-1em}{\normalfont\normalsize\bfseries}}\makeatother

\title{Vision at the Edge of Compression}
\author{Maximilian Kalcher\\ETH Zurich\\{\small mkalcher@ethz.ch}}

\begin{document}
\maketitle

\begin{abstract}
We show that a compact 2- to 16-byte code per image, obtained from a frozen
image embedding via residual $k$-means, is enough both to search large image
collections and to serve as the sole visual input to a vision-language model
(VLM). Rather than storing a
1.5\,KB embedding or re-running a vision encoder on the raw image for every
query, each image is encoded once into a code up to 768$\times$ smaller; after
that, the language model answers questions directly from those bytes without
ever seeing the pixels again. At 2.5~bytes (614$\times$ compression), a single
large first codebook still preserves the high-level concept of an image,
reaching 59.5\% ImageNet zero-shot accuracy (78\% of the uncompressed
embedding) whereas product and additive quantizers at the same size reach at
most 22.8\%. Below 2~bytes, performance drops sharply, losing about 22 points
per half byte removed. Additional residual codebooks progressively refine the
representation, and every prefix remains a valid code, so a single stored value
supports both coarse category search and finding a specific image. When a
LLaVA-style model is conditioned solely on this code, 8~bytes retain 85\% of
the uncompressed embedding's visual gain over a wrong-image control.
Information survives compression in a clear order: scene type emerges at
2~bytes and object identity around 4~bytes, while attributes and counting
remain partly lost even at 16~bytes. At web scale, a billion images fit in
2.5\,GB plus a shared 1.6\,GB codebook instead of 1.5\,TB, and a text query can
be scored against all of them in seconds.
\end{abstract}

\suppressfloats[t]
\begin{figure}[t]
\centering
\includegraphics[width=\linewidth]{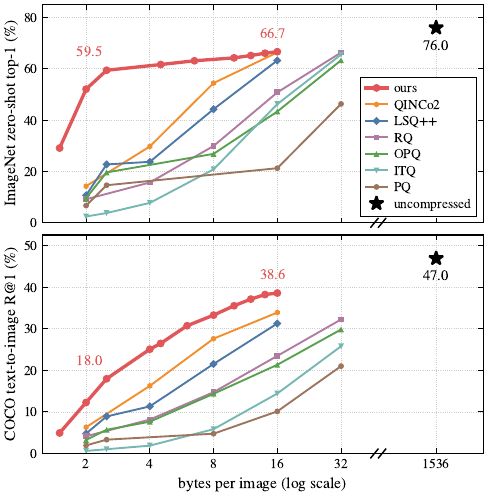}
\caption{\textbf{A few bytes keep most of what search needs.} ImageNet zero-shot
accuracy (top) and COCO text-to-image recall@1 (bottom) against stored bytes per
image. Below about 8~bytes, our codes with one large first codebook are far
ahead of published vector quantizers. At 2.5~bytes they keep 78\% of the
uncompressed embedding's zero-shot accuracy, at 1/614 of its size. Finding one
particular photo takes more bytes: at 16~bytes the code keeps 82\% of the
embedding's recall@1. Ours are read with trained heads and the
baselines by reconstruction (Table~\ref{tab:quant} compares both). Curves show
the best accuracy at or below each size.}
\label{fig:pareto}
\end{figure}

\begin{figure*}[t]
\centering
\includegraphics[width=\linewidth]{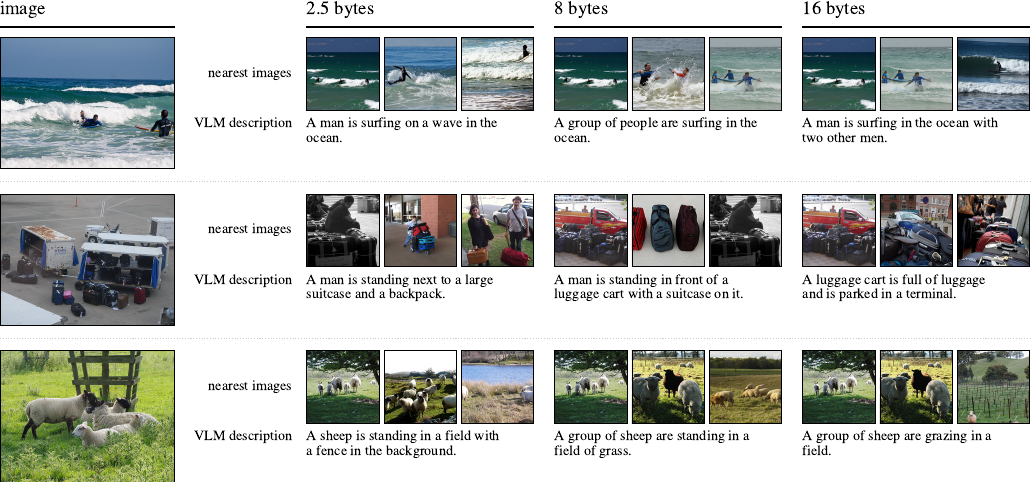}
\caption{\textbf{What a few bytes keep.} Three COCO images, each stored at
2.5, 8 and 16~bytes. For each size we show the three nearest of 55{,}000 images
when searching with a code of that size, and the description a VLM writes when
it reads only such a code (fitted with Lloyd's algorithm,
Section~\ref{sec:vlm}). At 2.5~bytes, the kind of scene is already right. More
bytes add counts and context: one surfer becomes several, one sheep becomes
a group, and a suitcase becomes luggage carts at an airport. Details can still be
wrong: no man stands by the luggage, and there are two surfers, not three. More examples are
in Appendix~\ref{app:examples}.}
\label{fig:teaser}
\end{figure*}

\section{Introduction}

Contrastive encoders such as CLIP~\cite{radford2021clip} and
SigLIP~\cite{zhai2023siglip} have turned image search into a nearest-neighbor
problem. Every image and every text query maps to a vector in a shared space,
and the images closest to the query are returned. At the scale of today's
collections these vectors are costly to keep. One embedding takes 1.5\,KB as 16-bit floats, so a billion images take 1.5\,TB. Asking a vision-language model (VLM) such as
LLaVA~\cite{liu2023llava,liu2023llava15} about an image costs again: the image encoder runs
anew, and hundreds of image tokens enter the language model, for every question.
Most of these bytes are never needed.

Existing methods address each half separately. Vector quantizers~\cite{jegou2011pq}
compress embeddings to 8 to 64~bytes and keep search fast. Token compression
shrinks a VLM's view of an image to a single token~\cite{cai2024m3,ye2024voco},
but that token is still a vector of several kilobytes. This paper shows that one
code of a few bytes does both jobs. We call it Nibble, since its sizes are
counted in half bytes. We quantize the embedding into a nested code with
$k$-means, fitted in minutes with e-means~\cite{bessa2026emeans}. A first codebook as large as the data allows, here $2^{20}$
entries, keeps the concept of an image in 2.5~bytes
(Figure~\ref{fig:pareto}). Further codebooks refine
what is left, and the bytes they add serve to find one particular photo. Every
prefix of the stored code is itself a code, so one stored value serves every
budget. The same code is also all a VLM needs to answer questions about the
image (Figure~\ref{fig:teaser}).

For search, 2.5~bytes reach 59.5\% ImageNet zero-shot accuracy, 78\% of the
uncompressed embedding, at 1/614 of its size (Figure~\ref{fig:pareto}).
Product and additive quantizers of the same size reach at most 22.8\%. They split their
bits over several small codebooks, and product quantization at 2~bytes
ends up using only 10.9 of its 16 bits. Finding one particular photo is harder.
At 16~bytes, the code keeps 82\% of the uncompressed embedding's recall@1 on
COCO, and the bytes needed to keep codes unique grow with the logarithm of the
collection size.
We call the edge of compression the size below which a code can no longer
tell apart what a query asks for. For concepts it lies at about 2~bytes: each half
byte removed below that costs about 22 points of zero-shot accuracy, while the
2.5-byte code is already within 7.2 points of the 16-byte code. For one particular photo it lies higher and
rises with the collection, since the code must at least be unique among all
stored images.

For understanding, we train LLaVA-1.5 models that see nothing but the code.
These models were trained before we switched to e-means and read codes fitted
with Lloyd's algorithm. Earlier work has shown a frozen language model an image as a handful of word
tokens~\cite{yu2023spae}. To our knowledge, no earlier work uses a code that is
also a search index, or measures on standard VLM benchmarks what such a code
keeps. What the model understands grows with the bytes in a clear
order (Figure~\ref{fig:understanding}): the kind of scene from 2~bytes, the
identity of objects from about 4, while attributes stop improving at about 8
bytes and counting is still improving at 16. We measure
what a model takes from an image against a control that shows it a wrong image.
At 8~bytes, the code keeps 85\% of what the uncompressed embedding adds over
this control. In detailed descriptions, each extra byte replaces guessed content with
observed content. At equal size, published quantizers serve the language model
just as well, but at 2.5~bytes only the large codebook also keeps search.

A billion images take 2.5\,GB as 2.5-byte
codes, plus a 1.6\,GB codebook that all of them share. Scoring a text query
against every code is a table lookup. One 48-core CPU server scans 228 million codes per
second, so a full pass over a billion images takes under 5 seconds. Any stored image can be handed to a language model without running the
image encoder again, which makes a question about four times cheaper to answer.
Code, codebooks and trained models will be released.

\section{Related Work}

Our work is closest to vector quantization for nearest-neighbor search. Product
quantization (PQ)~\cite{jegou2011pq} splits a vector into parts and quantizes each
part on its own. Later methods rotate the space first (OPQ)~\cite{ge2013opq}, quantize
residuals (RQ)~\cite{chen2010rvq}, combine codebooks
additively (LSQ++)~\cite{babenko2014aq,martinez2018lsq}, or learn the codebooks with a
neural network~\cite{huijben2024qinco,vallaeys2025qinco2}. Like us, these methods reconstruct an
approximation of the vector and compare it with the query. They differ from our
setting in two ways. First, their standard configurations spend the budget on
many codebooks of 256 entries, which we show fails below 8~bytes. Second, product
and additive quantizers are fitted separately for each budget. Residual
quantizers, including QINCo~\cite{huijben2024qinco} and QINCo2~\cite{vallaeys2025qinco2}, can be read at
any prefix, and our code is in fact a residual quantizer whose first codebook is
as large as the data allows. The QINCo paper reports that residual and additive
quantizers work better with fewer and larger codebooks. Our code takes this
observation to its end point. IVFADC~\cite{jegou2011pq} also puts a coarse
$k$-means quantizer in front of residual codes, but uses it to index the
collection, not as the code itself. Flat $k$-means with a million centroids has
indexed local descriptors~\cite{philbin2007vocab} and built a million
pseudo-classes for training retrieval models~\cite{an2023unicom}.
Coarse-to-fine $k$-means codes also index
images in vocabulary trees~\cite{nister2006vocabtree}, and residual codes serve
as coarse-to-fine identifiers in image generation~\cite{lee2022rqvae} and
generative retrieval~\cite{rajput2023tiger}.

Other work shrinks embeddings without codebooks: binary
hashing such as ITQ~\cite{gong2013itq,cao2017hashnet}, usually evaluated with class labels
rather than free text, and Matryoshka embeddings~\cite{kusupati2022mrl}, whose
first dimensions work on their own. Shen et
al.~\cite{shen2025beyondpixels} compress a CLIP embedding to 50 to 250~bytes.
Dubois et al.~\cite{dubois2021lossy} code a CLIP embedding in 120 to 310~bytes
within half a point of its ImageNet accuracy, using a new classifier for each task. Our
codes are up to two orders of magnitude smaller, and we use them directly, with
nothing trained per task.

For VLMs, recent work reduces the image tokens a language model reads down to
one or two~\cite{cai2024m3,hu2024mqt,li2024llamavid,ye2024voco,zhang2025llavamini}, but counts tokens,
not bytes: one token or its cached state still takes 8\,KB to 0.5\,MB.
ClipCap~\cite{mokady2021clipcap} feeds a language model one uncompressed CLIP
embedding, and discrete tokenizers~\cite{ge2024seed,jin2024lavit,yu2024titok}
turn an image into tens of codes or more. SPAE~\cite{yu2023spae} shows a
frozen language model as few as one to five word tokens per image, in few-shot
tasks. VLMs fed codec-compressed images
degrade below about 0.1 bits per pixel~\cite{zhang2026compressedvlm}, hundreds
of bytes to kilobytes per image, and generative codecs reach about 150~bytes~\cite{careil2024perco} spent on appearance. Our codes are one to two
orders of magnitude smaller, since they are made to be read by a model and not
to be viewed~\cite{duan2020vcm}.

\section{Method}
\label{sec:method}

We start from a frozen SigLIP-B/16 image encoder~\cite{zhai2023siglip}. Each
image passes through it once, when it is added to the collection. We normalize
the resulting 768-dimensional embedding $x$ to unit length. We do not change the
encoder, and from this point on we no longer need the image itself.

\paragraph{Codebooks.} The first level of the code assigns $x$ to the nearest of $2^{b_1}$ codewords in
a codebook $C_1$. We store only the index $i_1$ of
that codeword, which takes $b_1$ bits. We choose $b_1$ as large as the fitting
data allows. With 10 million images, a codebook of $2^{20}$ entries still leaves
about ten images per codeword, and accuracy keeps rising up to that size. Each following level $l$ takes
the part of $x$ that the earlier levels missed, $x-\sum_{j<l}C_j[i_j]$, and
assigns it to the nearest of $2^{16}$ codewords in its own codebook $C_l$. A code
with $L$ levels is the list of indices $(i_1,\dots,i_L)$ and takes
$\sum_l b_l/8$ bytes. We fit every codebook with e-means~\cite{bessa2026emeans}, a
mini-batch form of $k$-means that keeps a moving average of the count and the sum
of each cluster. In 5 passes over the data it reaches a lower error than 25
iterations of Lloyd's algorithm. It fits a $2^{20}$ codebook on 10 million
embeddings in 13 minutes on one GPU, where Lloyd's algorithm takes 4.6 hours.
We use two main codes. One uses 16-bit codebooks at every
level and runs from 2 to 16~bytes. The other starts with a 20-bit codebook and
adds 16-bit levels, giving 2.5, 4.5 and 6.5~bytes. We also use single first
codebooks of 8 to 18 bits, among them the 12-bit code of 1.5~bytes. The 8- and
12-bit codebooks are fitted without the normalization. Results at
2.5, 4.5 and 6.5~bytes use the second code, and all other results from 2~bytes
up use the first, except an 18-bit codebook of 2.25~bytes in Appendix~\ref{app:codebook}.

\begin{table*}[t]
\centering\small
\caption{\textbf{A few bytes are a usable view of the image.} LLaVA-1.5 models
with Vicuna-7B that differ only in their visual input (codes fitted with
Lloyd's algorithm, Section~\ref{sec:vlm}). Upper block: scores
(POPE is F1). Lower block: the share of the encoder's gain over a wrong image
that each input keeps, $(\text{score}-\text{its wrong image})/(\text{encoder}-
\text{its wrong image})$. Raw pixels: the 224\,px image as 49 patches of
$32\times32$ (9.4\,KB as JPEG at quality 75, mean over the five benchmarks). ---: not run.}
\label{tab:vlmacc}
\setlength{\tabcolsep}{4pt}
\begin{tabular}{lrrrrrrr}
\toprule
visual input & tokens & GQA & MMBench & POPE & MMStar & SEED & MME-P \\
\midrule
Nibble, 1.5 B & 1 & 41.9 & 41.2 & 72.7 & 27.4 & 42.7 & 980 \\
Nibble, 2 B   & 1 & 42.7 & 45.4 & 73.7 & 28.9 & 44.8 & 1041 \\
Nibble, 2.5 B & 1 & 43.3 & 49.7 & 74.2 & 29.3 & 44.8 & 1030 \\
Nibble, 4 B   & 2 & 44.3 & 49.8 & 75.5 & 28.4 & 46.5 & 1064 \\
Nibble, 8 B   & 4 & 44.8 & 53.3 & 76.8 & 29.8 & 47.5 & 1123 \\
Nibble, 16 B  & 8 & 45.1 & 53.2 & 77.2 & 30.8 & 48.4 & 1081 \\
uncompressed embedding & 1 & 46.6 & 53.6 & 79.0 & 33.5 & 50.6 & --- \\
encoder patch tokens & 196 & 48.0 & 55.1 & 79.0 & 31.3 & 54.0 & 1154 \\
raw pixels & 49 & 36.8 & 24.1 & 68.0 & 25.1 & 37.3 & 701 \\
wrong image (encoder) & 196 & 32.7 & 26.2 & 39.9 & 23.2 & 33.1 & 587 \\
\midrule
\multicolumn{8}{l}{\emph{share of the encoder's gain kept (\%)}} \\
Nibble, 1.5 B & & 50 & 58 & 46 & 43 & 43 & 51 \\
Nibble, 2 B   & & 58 & 74 & 51 & 52 & 55 & 68 \\
Nibble, 2.5 B & & 61 & 82 & 50 & 59 & 55 & 64 \\
Nibble, 4 B   & & 69 & 88 & 63 & 61 & 63 & 67 \\
Nibble, 8 B   & & 76 & 99 & 67 & 77 & 70 & 79 \\
Nibble, 16 B  & & 79 & 94 & 77 & 87 & 76 & 80 \\
uncompressed embedding & & 88 & 97 & 83 & 106 & 83 & --- \\
raw pixels  & & 11 & 7 & 6 & $-$7 & 15 & 4 \\
\bottomrule
\end{tabular}
\end{table*}

\paragraph{Nested prefixes.} The key property of this construction is that the levels are nested. Reading
only the first few indices gives a coarser approximation of the same embedding.
One stored code can thus be read at any of its lengths. A search system can
scan a large collection using only the first 2~bytes of each code, and read
further bytes only where a query needs them. Coding a new image costs one pass of the encoder
and one nearest-neighbor lookup per level, and fitting the codebooks is a
one-time cost (timings in Appendix~\ref{app:impl}).

\begin{figure}[t]
\centering
\includegraphics[width=\linewidth]{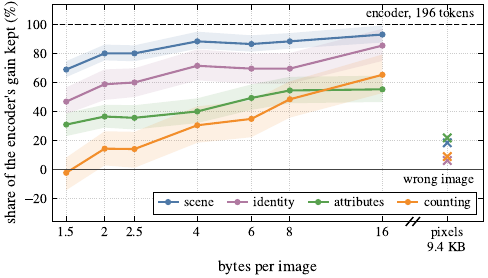}
\caption{\textbf{What a VLM understands at each size.} Share of the encoder's
gain over a wrong image that the VLM keeps, for four kinds of SEED-Bench
questions (95\% bootstrap intervals). The kind of scene is understood from
2~bytes and the identity of objects from about 4. Attributes level off at 8,
and counting still improves at 16. Crosses: a raw-pixel model that reads a
9.4\,KB image.}
\label{fig:understanding}
\end{figure}

\paragraph{Language model input.} To give the code to a language model, we turn each prefix into vectors with
small learned heads, one per level. Each head maps the sum of the chosen
codewords to a 256-dimensional vector. Every level produces one head
output, and a two-layer network maps each output to one input token of the
language model. A code of up to 2.5~bytes thus becomes a single token, and a
16-byte code becomes eight. For the language model, the code thus acts as an
image tokenizer with 1 to 8 tokens. We train this model with the standard two-stage
recipe of LLaVA-1.5~\cite{liu2023llava15}. It first aligns the tokens with
captions and then tunes on instruction data. At no point does the language model
see the image or its encoder features.

\paragraph{Search readout.} To search with a prefix of $k$ levels, we concatenate
the first $k$ head outputs into a $256k$-dimensional unit vector and compare it
with the first $256k$ dimensions (also unit-normalized) of a matching head on
the frozen text encoder. We train the heads after the
codebooks are fixed, with the sigmoid loss of SigLIP~\cite{zhai2023siglip} on
the captions of CC12M~\cite{changpinyo2021cc12m} and a distillation term, so
they only ever see quantized inputs (Appendix~\ref{app:impl}). A head's input is
fully determined by the prefix, so it runs once per distinct prefix rather than
once per image. At 2~bytes there are at most $2^{16}$ prefixes, which makes
scoring a table lookup; at 4~bytes and above most prefixes are unique, so the
non-linear heads run per image and full-gallery scoring is much slower. Search
also works without any heads: we then compare the sum of the chosen codewords
directly with the original text embedding, which keeps scoring additive across
levels (up to vector normalization) and avoids the heads altogether. The heads
matter little at 2~bytes.
Beyond that, they mainly help to find one particular photo, raising COCO recall@1 by
about 4 points at 4 to 16~bytes while costing up to 2.3 points of zero-shot
accuracy.

\paragraph{Memory.} The codebooks are fitted once and shared by every image, but they are not free.
With its readout heads, the $2^{20}$-entry codebook of the 2.5-byte code takes
1.6\,GB as 16-bit floats, and the $2^{16}$-entry codebook of the 2-byte code takes 0.1\,GB.
Published quantizers, in contrast, keep codebooks of a few to a few tens of megabytes. We
therefore compare memory at equal accuracy (Appendix~\ref{app:codebook}). Among
the sizes we ran, the cheapest quantizer that matches our 2-byte code needs 8~bytes per image, and the one that matches our 2.5-byte code needs 12 (a prefix of the 16-byte
QINCo2). Our codes
take less memory in total once a collection holds more than 15 million and 168
million images, respectively. At web scale they need almost 4 times less. For
2.3 billion images, the 2.5-byte code needs 7.4\,GB, the matching quantizer
28\,GB, and the embeddings 3.5\,TB. At 16~bytes there is no such saving, since the best
quantizer comes within half a point of our accuracy at the same size.

\section{Understanding with a Few Bytes}
\label{sec:vlm}

\paragraph{Setup.} We train LLaVA-1.5 models whose only view of an image is its stored code, with
Vicuna-7B~\cite{chiang2023vicuna} and Vicuna-13B as language models. With Vicuna-13B we train the 2.5- and 8-byte
codes and a patch-token model. All models
share the same data and training schedule. The data are the BLIP-558K captions
and the Mix-665K instructions~\cite{liu2023llava,liu2023llava15}, without the
OCR-VQA~\cite{mishra2019ocrvqa} part, whose images were not
available to us. The models differ only in what they see of the image. The
language models were trained before the final fit of the codebooks and read
codes fitted with Lloyd's algorithm. At 2, 4, 6, 8 and 16~bytes, these come from an
earlier fit whose codebooks and heads were fitted without the normalization step. At
2.5~bytes, the model reads the Lloyd codebook of $2^{20}$ entries with the first
index chosen before normalization, and at 1.5~bytes the Lloyd code of 12 bits. Their
zero-shot accuracy is 1.0 to 4.8 points below that of the final codes (Appendix~\ref{app:impl}). Besides
the codes, we train three reference models. The first reads the uncompressed
embedding through the same head, which was trained only on quantized inputs.
It tells us what the compression itself costs. The second sees SigLIP-B's 196 patch tokens, the usual input of a VLM. It
shows what is possible with far more information than one embedding. The third
sees 49 patches of raw pixels, a simple encoder-free model trained on the same
data. We evaluate on GQA~\cite{hudson2019gqa}, MMBench~\cite{liu2024mmbench},
POPE~\cite{li2023pope}, MMStar~\cite{chen2024mmstar},
SEED-Bench~\cite{li2024seedbench} and MME~\cite{fu2023mme} with
lmms-eval~\cite{zhang2024lmmseval}.

\begin{figure*}[t]
\centering
\includegraphics[width=\linewidth]{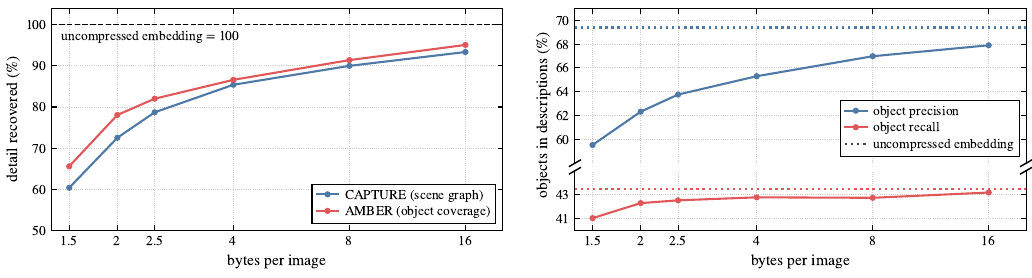}
\caption{\textbf{More bytes, more correct detail.} Left: the share of the detail
that the model gets from the uncompressed embedding and recovers from the code.
We place the 2.5-byte model shown a wrong image at 0\% and the uncompressed embedding at 100\%, on
DetailCaps (CAPTURE) and AMBER (object coverage). The two benchmarks follow the
same shape. Right: what the extra bytes change on DetailCaps (dotted: uncompressed embedding;
the axis is cut between the two curves). The share of named objects that
are really in the image rises toward the uncompressed embedding's 69.4\%. The
share of the image's objects that are found is close to its ceiling from the
smallest code on (with a wrong image, the two shares are 43.8\% and 34.5\%).}
\label{fig:detail}
\end{figure*}

\paragraph{Benchmark scores.} We find that a few bytes are a usable view of an image (Table~\ref{tab:vlmacc}).
Averaged over GQA, MMBench, POPE, MMStar and SEED-Bench, a model that sees 8~bytes reaches 95\% of the scores of the model that sees the uncompressed
embedding. A single token from a 2.5-byte code still reaches 91\%. The raw-pixel model reads 49 tokens of a 9.4\,KB image, yet it is worse
than the 1.5-byte code on every benchmark. The 196 patch tokens of the same
encoder are only slightly better than the uncompressed embedding. They gain 1.4
points on GQA, 1.5 on MMBench and 3.4 on SEED-Bench, and they are no better on
POPE and MMStar.\footnote{Reading the second-to-last encoder layer, as LLaVA-1.5
does, raises the patch-token model to 51.3 GQA, 57.6 MMBench and 61.0
SEED-Bench. We compare against the encoder's own output, the same layer our
code is built from.} With this encoder, pooling an image into one vector costs
little on these benchmarks, and the pooled vector bounds what any code of it
can reach. Our patch-token reference is weaker than standard LLaVA-1.5, which uses
a larger CLIP encoder at 336\,px and reaches 62.0 on GQA~\cite{liu2023llava15}.

\paragraph{Wrong-image control.} High scores alone do not prove that a model uses the image. Many questions can
be answered from language alone. We therefore repeat every evaluation while
showing the model the wrong image: the most recent earlier image that differs
from the one the question is about. All models then fall to similar levels, 33
to 35 on GQA and 22 to 26 on MMBench. Only on POPE do they differ. In all shares we
subtract each model's own control (Appendix~\ref{app:controls}). This level is
roughly what the language model knows without looking, and it is about 60\% of the scores of the uncompressed embedding. What a model gains above this level is what it takes from the
image. The 8-byte code keeps 67\% to 99\% of the gain that the patch-token model
achieves, depending on the benchmark. Averaged over GQA, MMBench, POPE, MMStar
and SEED-Bench, the code keeps 48\% of this gain at 1.5~bytes, 61\% at 2.5~bytes, 78\% at 8~bytes and 83\% at 16~bytes. The uncompressed embedding itself
keeps 91\%, so the 8-byte code keeps 85\% of what its own embedding adds. Of what the 16-byte code loses, about half is due to pooling the
image into one vector and half to compressing that vector. The raw-pixel model
keeps at most 15\% on any benchmark in Table~\ref{tab:vlmacc} and is nearly blind. A stronger baseline evaluates the
clean-trained patch-token model on JPEG-compressed images (qualities 1 and 10,
without retraining on JPEG).\footnote{JPEG runs use the first 2{,}000
questions of each benchmark and the encoder's wrong-image control on the same
questions.} At 1.7\,KB per image, JPEG keeps 41\% of the gain, less than our
1.5-byte code. At 2.9\,KB it keeps 81\%, about as much as our 16-byte code,
which is 180 times smaller.

\begin{table*}[t]
\centering\small
\caption{\textbf{One large codebook beats many small ones.} ImageNet zero-shot
accuracy (\%) of quantizers at equal bytes (76.0 uncompressed). All columns
but the last are read by comparing the reconstruction with the same text
embedding, and the last with our trained heads. Baselines use
their default 256-entry codebooks, fitted on 1 million CC12M embeddings.
QINCo2 is the small variant, trained for 25~epochs (8 at 16~bytes), far less
than in~\cite{vallaeys2025qinco2}.
Our codebooks are fitted with e-means on 10 million embeddings (mean over
three fits). \emph{Nibble, no heads}: our codebooks read by plain
reconstruction, without trained heads. At 2~bytes, our code is a single
$2^{16}$ codebook.}
\label{tab:quant}
\setlength{\tabcolsep}{4pt}
\begin{tabular}{rrrrrrr}
\toprule
bytes & PQ & OPQ & LSQ++ & QINCo2 & Nibble, no heads & Nibble \\
\midrule
2  & 6.7  & 9.6  & 10.7 & 14.3 & 52.1 & 52.1 \\
4  & 7.5  & 17.1 & 23.8 & 29.8 & 58.2 & 57.7 \\
8  & 10.4 & 26.9 & 44.3 & 54.5 & 64.6 & 62.9 \\
16 & 21.3 & 43.4 & 63.3 & 66.4 & 69.0 & 66.7 \\
\bottomrule
\end{tabular}
\end{table*}

\paragraph{Other quantizers.} Published quantizers serve the language model just as well at the same size.
A model that reads the embedding decoded from LSQ++ at 2.5~bytes keeps 60.5\% of
the encoder's gain, against 61.3\% for our code, and one that reads QINCo2 at 8~bytes keeps 80.1\%, against 77.7\% (Appendix~\ref{app:vlmquant}). How much a
language model takes from a code depends on the size of the code, not on the
quantizer. At 2.5~bytes, however, only
the large codebook also keeps search.

\paragraph{Kinds of questions.} The same measurement, applied to the kinds of questions in SEED-Bench, shows
what a few bytes carry and what they do not (Figure~\ref{fig:understanding}).
Questions about the kind of scene are partly answered at 1.5~bytes, where the
code keeps 69\% of the encoder's gain. From 2~bytes on, it keeps 80\% or more.
Questions about the identity of objects need a little more and reach 72\% at 4~bytes. Attributes such as color and material, and above all counting, need many
more bytes. On counting, the code keeps only 14\% of the encoder's gain at 2.5~bytes, 48\% at 8~bytes and 65\% at 16~bytes. The edge of
compression thus depends on the question: about 2~bytes for the kind of scene,
about 4 for the identity of objects, and beyond our 16~bytes for counting.

\paragraph{Detailed descriptions.} Benchmark questions with short answers say little about how much of an image a
model sees. We therefore also ask every model to describe images in detail. We
score the descriptions with two benchmarks that need no language model as judge.
DetailCaps~\cite{dong2024detailcaps}, scored with CAPTURE, compares the objects,
attributes and relations in a description with those in reference descriptions.
AMBER~\cite{wang2023amber} counts how many of an image's objects a description
mentions and how many it invents. To make the numbers easy to read, we place
each model between two reference points. The 2.5-byte model shown the wrong image sits
at 0\%, and the model given the uncompressed embedding at 100\%. We see detail rise
steadily with every byte (Figure~\ref{fig:detail}). On CAPTURE, the code
recovers 60\% of the detail at 1.5~bytes, 79\% at 2.5~bytes, 90\% at 8~bytes and
93\% at 16~bytes. On AMBER object coverage, the shares are 66\%, 82\%, 91\% and 95\%.

Looking closer, we find that the extra bytes make descriptions more accurate
rather than more complete. From 1.5 to 16~bytes on DetailCaps, the share of named objects that are really in
the image rises from 59.5\% to 67.9\%. For relations between objects, it rises
from 42.7\% to 51.1\%. The amount of correct content found changes much less,
from 41.0\% to 43.2\% for objects. Meanwhile, the share of invented objects in
AMBER falls from 44.7\% to 27.8\%. With few bytes, the language model fills its
descriptions with plausible content from its prior knowledge. Each additional byte replaces some of that
guessing with observation.

\paragraph{Language model size.} A larger language model makes better use of the same bytes on question
benchmarks, but it does not find more in them. With Vicuna-13B, scores on question benchmarks rise, for
example from 53.3 to 57.6 on MMBench with the 8-byte code. In descriptions,
however, the 13B model covers the same objects as the 7B model (40.3\% against
40.2\% at 2.5~bytes) and invents fewer of them (34.6\% against 35.9\%). It also
mentions fewer attributes, which lowers its CAPTURE score by about a point. We
see the same pattern when both models read patch tokens. How much detail a
description can contain is set by the bytes, not by the size of the model that
reads them.

\paragraph{Cost.} Reading a code is also cheap. For an image already in the collection, a 64-token question on
Vicuna-7B (prefill only, excluding answer generation) costs 0.86 TFLOPs with a
one-token code (up to 2.5~bytes; 0.90 and 0.95 TFLOPs for 4-token 8-byte and
8-token 16-byte codes) against 3.5 for the patch-token model, about four times
less. With a code, the text of the question dominates the cost. The image part
alone, one token instead of 196, is about 200 times cheaper (about 50 and 25
times cheaper at 8 and 16~bytes).

\section{Searching with a Few Bytes}
\label{sec:search}

\begin{figure*}[t]
\centering
\includegraphics[width=\linewidth]{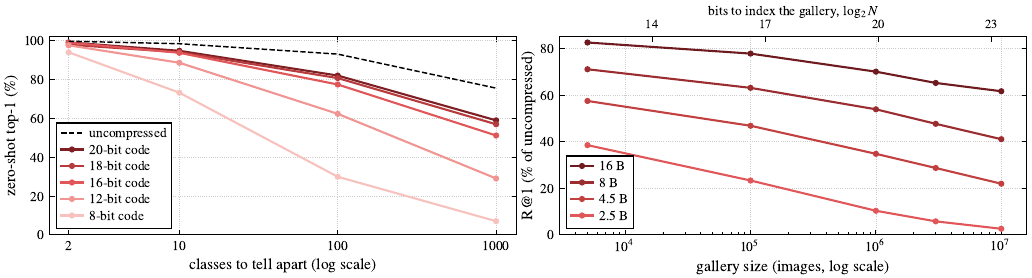}
\caption{\textbf{The edge depends on what a query must tell apart.}
Left: a single first-level code of 20 bits keeps 78--99\% of the uncompressed
embedding's zero-shot accuracy when it separates 2 to 1{,}000 ImageNet classes.
An 8-bit code falls from 94\% to 9\% of it. Right: finding one particular photo
needs more bytes. We search for COCO validation images by their captions, among a
growing number of CC12M images. At 2.5~bytes, codes collide as the collection
grows, and
recall@1 falls to 3\% of the uncompressed embedding at 10 million images, while
16~bytes keep 62\%. The top axis gives the bits needed just to index the
gallery. Codes are read with their heads, and queries on the right are the
first caption of each image (Appendix~\ref{app:impl}).}
\label{fig:edge}
\end{figure*}

\paragraph{Setup.} We fit all codebooks on SigLIP-B/16 embeddings of CC12M, the baseline
quantizers on 1 million and ours on 10 million. We measure ImageNet~\cite{deng2009imagenet}
zero-shot accuracy with the 80 standard prompts, and text-to-image recall on
COCO~\cite{lin2014coco} and Flickr30k~\cite{young2014flickr}, using the 5k
validation split of COCO and the 1k test split of Flickr30k
from~\cite{karpathy2015}, with every caption as a query. The uncompressed embedding reaches 76.0\% zero-shot accuracy.
We read the published quantizers by comparing their
reconstruction with the same text embedding, and our codes with their trained
heads unless stated otherwise.

\paragraph{One large codebook.} How the bits are spent decides the result (Table~\ref{tab:quant}). At 2~bytes, the six
published methods in Figure~\ref{fig:pareto}, from binary hashing (ITQ) and product quantization to the
neural QINCo2, reach between 2.5\% (ITQ) and 14.3\% (QINCo2) zero-shot accuracy. Our 2-byte code is one $k$-means codebook of $2^{16}$ entries, which takes
0.1\,GB and is shared by all images. It reaches 52.1\% with or without heads,
more than three and a half times the best learned quantizer. The gain at this
size thus comes entirely from spending the bits on one large codebook, not from
anything we train. The codebook does need enough
data: fitted on the baselines' 1 million embeddings instead of 10 million, it
reaches 48.6\%, still more than three times their best.

The reason shows in how the codes use their bits. The two 256-entry
indices of product quantization at 2~bytes are strongly dependent: only 23{,}900
of the 65{,}536 index pairs ever occur on CC12M, and the code carries 10.9 bits of
entropy. Rotated product quantization carries 13.6 bits, and one codebook of
$2^{16}$ entries 15.9 of its 16 bits. Product codes cannot place their points
freely~\cite{gray1998quantization}, so at a few bytes they spend much of the
budget on index pairs that no image uses. The same holds at 20 bits. PQ, OPQ and LSQ++ with two codebooks of 1{,}024
entries reach at most 22.8\% with 20 bits, while one codebook of $2^{20}$
entries reaches 59.8\%, all read by reconstruction. Accuracy rises with the size of the first
codebook and has not flattened at 20 bits, but the rise slows at 16 bits. Each
4 bits added up to there bring about 22~points, and the next 4 bring about 7 (Appendix~\ref{app:codebook}).
Below 2~bytes a code therefore loses the concept quickly, down to 29\% at 1.5~bytes and 7\% at 1 byte. This bend is the edge of compression for concepts. With a
$2^{20}$ first codebook, 2.5~bytes reach higher accuracy than 4~bytes with
16-bit levels (59.5\% against 57.7\%).

\paragraph{Larger budgets.} Learned quantizers come closer at 8 to 16~bytes but stay behind. With both read by reconstruction, our code
reaches 69.0\% zero-shot accuracy at 16~bytes against 66.4\% for QINCo2, and
29.0\% COCO recall@1 at 8~bytes against 27.6\%. Read at its prefixes, however, the same
16-byte QINCo2 code reaches only 10.1\%, 23.2\% and 46.4\% at 2, 4 and 8~bytes, below QINCo2 models fitted for each budget, and 59.9\% at 12. Its
authors report prefixes close to per-budget models in reconstruction error. We
measure zero-shot accuracy on a small variant after 8 epochs, so the two
findings do not conflict. Our nested
code serves every budget from one stored value. The same recipe gives the same
picture on a second encoder, SigLIP2-B/16~\cite{tschannen2025siglip2}, and the codes carry over to video
frames without refitting (Appendix~\ref{app:encoder}).

\paragraph{Fitting the codebooks.} Fitting the codebooks with e-means helps at
every size (Table~\ref{tab:emeans}). With heads trained in the same way on the same data, codes
fitted with e-means score 0.5 to 2.2 points higher in zero-shot accuracy than
codes fitted with Lloyd's algorithm (Tables~\ref{tab:emeans} and~\ref{tab:frontier}),
and up to 2.4 points higher in COCO recall@1. The gain is smallest for a first
level alone and grows with the residual levels. On the first level, e-means reaches a 0.65\% lower quantization error than
Lloyd's algorithm at $2^{16}$ entries, and a 3.8\% lower one at $2^{20}$. At $2^{16}$ entries, Lloyd's
algorithm leaves 16 codewords empty and 2{,}099 with fewer than ten images,
while e-means leaves no codeword empty or with fewer than ten images. Two measures move the other way: Flickr recall@1 is 0.7 points lower at
2~bytes, and for broad queries, which name a group of ImageNet classes,
precision is up to 2.3 points lower at longer codes (Appendix~\ref{app:search}). The gain can also be spent on size. With e-means,
a 12-byte code exceeds the 16-byte Lloyd code on all three metrics
(65.2\%, 37.2\% and 61.8\% in zero-shot accuracy, COCO and Flickr recall@1,
against 64.5\%, 36.3\% and 61.5\%). A billion images then take 12\,GB
instead of 16\,GB.

\begin{table}[t]
\centering\small
\caption{\textbf{Codebooks fitted with e-means score higher at every size.}
ImageNet zero-shot accuracy and COCO text-to-image recall@1 (\%) of our codes,
read with heads trained in the same way for both algorithms. E-means: mean over three
fits, each with its own heads (one fit at 1.5~bytes). Lloyd: one fit.}
\label{tab:emeans}
\setlength{\tabcolsep}{4pt}
\begin{tabular}{rrrrrr}
\toprule
 & & \multicolumn{2}{c}{zero-shot} & \multicolumn{2}{c}{COCO} \\
\cmidrule(lr){3-4}\cmidrule(lr){5-6}
bytes & first codebook & Lloyd & e-means & Lloyd & e-means \\
\midrule
1.5 & $2^{12}$ & 28.1 & 29.1 & 4.6 & 4.9 \\
2   & $2^{16}$ & 50.6 & 52.1 & 11.9 & 12.3 \\
2.5 & $2^{20}$ & 58.9 & 59.5 & 17.3 & 18.0 \\
4   & $2^{16}$ & 56.1 & 57.7 & 24.6 & 25.1 \\
4.5 & $2^{20}$ & 60.4 & 61.7 & 24.8 & 26.5 \\
8   & $2^{16}$ & 60.7 & 62.9 & 31.7 & 33.3 \\
16  & $2^{16}$ & 64.5 & 66.7 & 36.3 & 38.6 \\
\bottomrule
\end{tabular}
\end{table}

\paragraph{Deeper levels.} The deeper bytes are not wasted, but they buy something different. From the 2.5-byte to the
16-byte code, Flickr recall rises from 37.8\% to 63.7\% and COCO recall from 18.0\%
to 38.6\%. Zero-shot accuracy moves by only 7.2 points. The first level tells
the system which region of the embedding space an image belongs to. The
following levels tell apart the images within that region. Because of this
division of labor, the bytes a query needs depend on how specific it is
(Appendix~\ref{app:search}). A broad query such as ``a dog'' reaches 94\% of its
best precision with only 2~bytes, at 139 million images per second on one GPU.
On a 48-core CPU server, a scan of 2.5-byte codes that looks up precomputed head
outputs runs at 228 million codes per second.
A query for one of the 1{,}000 ImageNet classes comes within 3\% of its best at
2.5~bytes, when the first codebook has $2^{20}$~entries. A query for one
particular photo needs about 12 of the 16~bytes to come within 5\% of the full
code's score, and one GPU scores all 16~bytes at 1.1
million images per second. The prefix also works as a first stage. In the gallery
of Figure~\ref{fig:edge} at about 1 million images, we keep the 10{,}000 best by the first 2~bytes and
rerank them with all 16~bytes. This gives 15.3\% recall@1, against 15.4\% when
every image is scored with 16~bytes. With the first 4~bytes, 1{,}000 candidates
are enough.

\paragraph{Collection size.} What sets the budget, and with it the edge of compression, is how many things a query must tell apart
(Figure~\ref{fig:edge}). When the code has to separate 2, 10, 100 or 1{,}000
classes, the 2.5-byte code keeps 99\%, 96\%, 88\% and 78\% of the embedding's
accuracy. To find one photo among $N$, its code must first be unique. With 2.5~bytes and a million images, 82\% of the photos we search for share their exact
code with another image. With 16~bytes none do, and recall stays at 70\% of the
uncompressed embedding. With 4.5~bytes (36 bits), 0.7\% of the photos still collide at one
million images and 1.7\% at 10 million. A code thus needs about $\log_2 N$ plus
13 to 16 bits before nearly all codes are unique. A simple model explains this margin. The code is fitted before the
collection is known, so it sorts images into cells much like a hash function.
If an image's cell holds a share $p$ of all images, no other image among $N$
shares it with probability about $e^{-Np}$. With $2^b$ equally full cells,
keeping collisions near 1\% thus takes about $\log_2 N + 7$ bits. The rest of
the margin is lost to uneven cells. COCO photos crowd into few cells, so 33\% of
them already share a 20-bit code among 5{,}000 images. From this one rate and
the code's entropy of 19.6 bits on CC12M, the model predicts 41\%, 81\%, 99\%
and 100\% collisions at 100{,}000, 1 million, 3 million and 10 million images,
without fitting anything. We measure 43\%, 82\%, 97\% and 100\%. The bytes
needed to keep codes unique thus grow only with the logarithm of the collection
size.

\section{Discussion}

For a practitioner, the recipe is short. Embed each image once with a frozen
contrastive encoder. Fit a first codebook with e-means on about ten training
images per entry, add residual codebooks of $2^{16}$ entries, and store up to 16~bytes per image. Read only the first level, 2 to 2.5~bytes depending on its
size, for broad search, which scans a billion images in seconds.
Read the full code to find one particular photo. Hand the same code to a VLM trained on it to answer questions
without the image. Throughout our experiments, this simple design kept beating
more elaborate variants. Two smaller first codebooks, whether they split the embedding in halves or
add up, were clearly worse than a single large one. Fitting is cheap: on one
consumer GPU, e-means fits either code on 10 million embeddings in under 20
minutes, so a new collection can get codebooks of its own; their heads must
then be trained as well.

The limits are just as concrete. Below 2~bytes the code quickly loses even the
concept of an image. Finding one particular photo among 5{,}000 needs about 12~bytes to come close
to the full code, and even 16~bytes keep only 82\% of the embedding's recall@1,
and less as the collection grows. Scoring all 16~bytes with the non-linear readout heads is over 100
times slower than scoring the first 2~bytes. A shortlist from the first bytes
avoids most of this work (or plain reconstruction without heads avoids the heads
altogether at the cost of 3.8 points of COCO recall@1), though we measured the
shortlist's recall on one gallery and did not measure its speed. Our 2.5-byte and
16-byte results come from two codes, since we ran the code with the $2^{20}$
first codebook only up to 6.5~bytes. The language models read codes from an earlier fit with Lloyd's
algorithm, not the codes behind the search results (Section~\ref{sec:vlm}). Codebooks fitted with e-means lose up to 2.3 points of precision on broad
queries at long codes. Attributes and counting are still
partly lost at 16~bytes. Text inside images is lost by design, since the code
keeps what a caption would say, not the exact letters. The codebooks take up to
1.6\,GB, so collections of fewer than 15 to 168 million images are cheaper with
a conventional quantizer (Section~\ref{sec:method}). Our VLM results
use a single encoder, SigLIP-B/16, and a VLM that reads patch tokens of a
stronger encoder sees more than any code of one vector. Finally, our 13B results come
from a single training run. Two runs of the 7B models differ by up to 2 points.
Within these limits, Nibble shows that a few bytes per image are enough to
keep, search and question a collection, where current practice stores kilobytes per image and
runs the image encoder for every question.

\section*{LLM Usage Statement}

We used a large language model, Claude Opus 5.5 (Anthropic), as an assistant
in this work. It helped us run the experiments, and we discussed ideas and
their implementation with it. It also checked sources and references. We
directed each step, reviewed the code, the numbers and the references, and
take full responsibility for the content.

\clearpage

\clearpage
\appendix
\section{Codebook Details}
\label{app:codebook}

\begin{figure}[t]
\centering
\includegraphics[width=\linewidth]{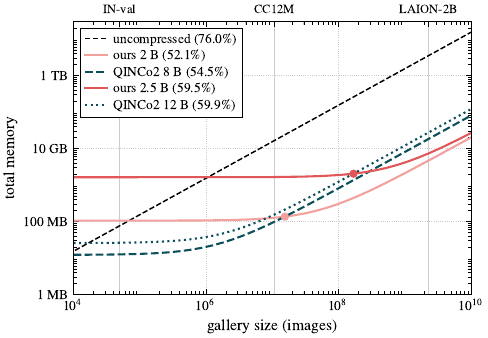}
\caption{\textbf{Beyond 15 to 168 million images, our codes need less memory
than a matching quantizer.} Each of our codes is paired
with the cheapest published quantizer that reaches at least its ImageNet
zero-shot accuracy (in parentheses). Dots mark where the two totals cross, and
the top axis gives the sizes of ImageNet validation, CC12M and LAION-2B. Totals include everything needed to decode:
codebooks and readout heads for ours, all network weights for QINCo2. The
12-byte QINCo2 is a prefix of the 16-byte model. Our
shared codebook costs 0.1 to 1.6\,GB once. A quantizer that stores 4 to 5 times
more bytes per image is cheaper below 15 million (2~bytes) and 168
million (2.5~bytes) images. Above that, our codes need almost 4 times less
memory at web scale.}
\label{fig:memmatched}
\end{figure}

\begin{figure}[t]
\centering
\includegraphics[width=\linewidth]{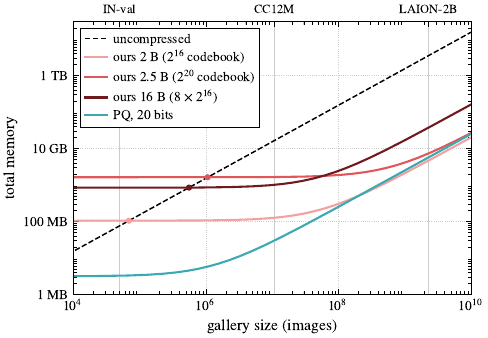}
\caption{\textbf{The codebook is a one-time cost.} Total memory, codebooks and
heads included, against the number of stored images. We show our codes at 2~bytes (one $2^{16}$-entry codebook), 2.5~bytes ($2^{20}$ entries) and 16~bytes
(eight $2^{16}$-entry codebooks), next to 20-bit product quantization, whose
codebooks are the smallest. Each of our
codes needs less memory than the uncompressed embeddings (dashed) beyond the marked point:
about 68{,}000 images at 2~bytes, 552{,}000 at 16~bytes and 1.1 million at 2.5~bytes.}
\label{fig:memory}
\end{figure}

Table~\ref{tab:frontier} gives the sweep over the first codebook behind the
edge of compression for concepts. Figures~\ref{fig:memmatched}
and~\ref{fig:memory} give the memory comparison of the main text.

\begin{table*}[t]
\centering\small
\caption{\textbf{Accuracy rises with the size of the first codebook.} Each row is
a code of the given size: its first codebook, followed by 16-bit residual levels,
fitted with e-means. ImageNet zero-shot accuracy and text-to-image recall@1 (\%)
on COCO-5k and Flickr-1k, read with heads in the protocol of the main text. Mean
over three fits at 2, 2.5, 4.5, 8 and 16~bytes; one fit otherwise. The Lloyd column
gives the same codes fitted with Lloyd's algorithm.}
\label{tab:frontier}
\begin{tabular}{rrrrrr}
\toprule
 & & \multicolumn{2}{c}{zero-shot} & & \\
\cmidrule(lr){3-4}
bytes & first codebook & Lloyd & e-means & COCO & Flickr \\
\midrule
1    & $2^{8}$ & 6.5 & 7.0 & 1.2 & 3.9 \\
1.5  & $2^{12}$ & 28.1 & 29.1 & 4.9 & 14.7 \\
2    & $2^{16}$ & 50.6 & 52.1 & 12.3 & 30.6 \\
2.25 & $2^{18}$ & 56.2 & 57.3 & 15.7 & 35.2 \\
2.5  & $2^{20}$ & 58.9 & 59.5 & 18.0 & 37.8 \\
4.5  & $2^{20}$ & 60.4 & 61.7 & 26.5 & 48.1 \\
8    & $2^{16}$ & 60.7 & 62.9 & 33.3 & 56.8 \\
16   & $2^{16}$ & 64.5 & 66.7 & 38.6 & 63.7 \\
\midrule
1536 & uncompressed & \multicolumn{2}{c}{76.0} & 47.0 & 73.8 \\
\bottomrule
\end{tabular}
\end{table*}

Zero-shot accuracy from the first codebook alone grows with its size: 7.0\% at
8 bits, 29.1\% at 12, 52.1\% at 16, 57.3\% at 18 and 59.5\% at 20. Each extra 4
bits adds about 22 points up to 16 bits, and 7.4 points after that
(Table~\ref{tab:frontier}). This
bend is what the main text calls the edge of compression for concepts. Data
limits how large the codebook can grow. A codebook of $2^{22}$ entries fitted on
10 million images would leave fewer than three images per codeword. Over three fits, each with its own heads, the standard deviation of zero-shot
accuracy is at most 0.4 points for the 16-bit code and 0.2 points for the code
with a $2^{20}$ first codebook. The trained heads help caption retrieval beyond 2~bytes. In the protocol of
the main text, they raise COCO
recall@1 from 21.1\% to 25.1\% at 4~bytes, from 29.0\% to 33.3\% at 8 and from
34.8\% to 38.6\% at 16, while zero-shot accuracy drops by up to 2.3
points. At 2~bytes they add about one point of COCO recall. In Figure~\ref{fig:pareto}, each
curve is the best accuracy a method reaches at or below a size. For ours, the
best is taken over the 16-bit code, the code with the $2^{20}$ first codebook
and the 1.5-byte code, all read with heads.

\section{Published Quantizers as VLM Input}
\label{app:vlmquant}

The main text states that published quantizers serve the language model as
well as our code at the same size. To test this, we train two further LLaVA-1.5 models with Vicuna-7B on the same data and
schedule as ours. They read the 768-dimensional embedding decoded from LSQ++ (two codebooks of
1{,}024 entries, 2.5~bytes) and from QINCo2 (8~bytes) directly as a single token through
the same two-layer network, without our frozen 256-dimensional readout heads
(whereas the uncompressed-embedding reference of Table~\ref{tab:vlmacc} passes
through the first frozen head). Table~\ref{tab:vlmquant} compares them with our codes of the
same size. The LSQ++ model scores 43.3 on GQA, 45.4 on MMBench, 75.0 on POPE, 28.7 on
MMStar and 44.4 on SEED-Bench, and 34.1, 25.3, 53.7, 23.5 and 33.3 when shown
the wrong image. The QINCo2 model scores 46.1, 51.9, 77.1, 30.2 and 49.2, and
33.4, 25.9, 46.9, 24.2 and 33.3 on the wrong image. GQA and SEED-Bench of the
LSQ++ model were evaluated in a different software environment from the other
runs. One benchmark scored in both (MMStar, 8~bytes) differs by 0.8 points,
within its standard error of 1.2.

\begin{table*}[t]
\centering\small
\caption{\textbf{At equal size, the quantizer barely matters to the language
model.} Share of the encoder's gain over a wrong image that each input keeps
(\%), each model against its own wrong-image control. ImageNet zero-shot
accuracy of the codes the language models read: ours with heads (the earlier fit of
Appendix~\ref{app:impl}), the quantizers by reconstruction. The quantizers enter
the language model as one token, our 8-byte code as four.}
\label{tab:vlmquant}
\setlength{\tabcolsep}{4pt}
\begin{tabular}{lrrrrrrr}
\toprule
visual input & GQA & MMBench & POPE & MMStar & SEED & mean & zero-shot \\
\midrule
LSQ++, 2.5 B & 60 & 70 & 55 & 64 & 53 & 60.5 & 22.8 \\
Nibble, 2.5 B & 61 & 82 & 50 & 59 & 55 & 61.3 & 58.0 \\
\midrule
QINCo2, 8 B  & 83 & 90 & 77 & 74 & 76 & 80.1 & 54.5 \\
Nibble, 8 B   & 76 & 99 & 67 & 77 & 70 & 77.7 & 58.2 \\
\bottomrule
\end{tabular}
\end{table*}

\section{Search at Each Prefix}
\label{app:search}

\begin{figure}[t]
\centering
\includegraphics[width=\linewidth]{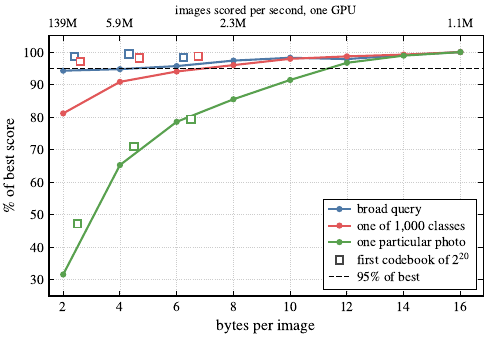}
\caption{\textbf{The bytes a search needs follow how specific it is.} One stored
code read at increasing length, for three kinds of text query, each as a share
of its best score (dashed: 95\%). The top axis gives the images scored per
second on one GPU for the 16-bit chain (measured on the Lloyd codebooks, with
prefix deduplication done offline before timing). A broad query is answered almost as well from 2~bytes as from
16. One of 1{,}000 classes needs 8~bytes with 16-bit levels, but only 2.5~bytes with a first codebook of $2^{20}$
entries (open squares, plotted at 2.5, 4.5 and 6.5~bytes with small horizontal
offsets to avoid overlap). One particular photo among 5{,}000 needs 12~bytes.}
\label{fig:search}
\end{figure}

Figure~\ref{fig:search} reads one stored code at each of its lengths, for three
kinds of text query, and supports the search results of the main text. A broad query names a group of ImageNet classes under one
WordNet node, such as dogs, birds or furniture. We use 19 such groups and
report the precision of the first 100 results among the 50{,}000 ImageNet
validation images. The query is the group name in the 80 ImageNet prompts, for example ``a photo
of a dog''. Averaged over the groups, 2~bytes reach 94\% of the precision at
16~bytes. A class query names one of the 1{,}000 ImageNet classes, and
we report the precision of the first 10 results. A query for one particular photo
is the first caption of a COCO image, and we report recall@1 among the 5{,}000 COCO validation images. Codes are read with their heads, and images are resized to 256 pixels and
cropped to 224. Each curve is divided by its highest value over the
lengths of the 16-bit code. Fitted with e-means instead of Lloyd's algorithm, the 16-bit code reaches the
same broad-query precision up to 6~bytes. Beyond 6~bytes it is 0.8 to 2.3
points lower, and the code with a $2^{20}$ first codebook is 0.7 and 1.8 points
lower at 4.5 and 6.5~bytes. Class precision and recall@1 are higher at nearly
every size. The broad-query measure averages only 19 groups and comes from one
fit.

\section{A Second Encoder and Video}
\label{app:encoder}

The search results of the main text use one encoder. We repeat them on
SigLIP2-B/16~\cite{tschannen2025siglip2} with the same recipe. We refit our
codebooks on 10 million CC12M embeddings of the new encoder and the baselines on
1 million. We trained no heads for this encoder, so we read all codes by
reconstruction and compare with the same readout on SigLIP-B/16
(Table~\ref{tab:siglip2}). The results agree. A 2.5-byte code keeps 79\% of the uncompressed zero-shot
accuracy on SigLIP-B/16 and 78\% on SigLIP2-B/16. At 2~bytes, product
quantization, OPQ, ITQ and LSQ++ reach between 2.1\% and
10.0\% on SigLIP2, against 52.7\% for our code. We did not run RQ and QINCo2 on
this encoder. At 16~bytes, LSQ++ reaches 64.9\% zero-shot accuracy, 6.4 points
below our code, and 37.6\% and 64.5\% recall@1 on COCO and Flickr, against
41.0\% and 67.8\% for our code.

\begin{table*}[t]
\centering\small
\caption{\textbf{The recipe carries over to a second encoder.} Our codes on
SigLIP-B/16 and refitted on SigLIP2-B/16, read by reconstruction without heads
in the protocol of the main text. ImageNet zero-shot accuracy and text-to-image
recall@1 (\%) on COCO-5k and Flickr-1k. Codes of 2.5, 4.5 and 6.5~bytes start
with a $2^{20}$-entry codebook, the others with $2^{16}$ entries.}
\label{tab:siglip2}
\begin{tabular}{rrrrrrr}
\toprule
 & \multicolumn{3}{c}{SigLIP-B/16} & \multicolumn{3}{c}{SigLIP2-B/16} \\
\cmidrule(lr){2-4}\cmidrule(lr){5-7}
bytes & zero-shot & COCO & Flickr & zero-shot & COCO & Flickr \\
\midrule
2    & 52.1 & 11.4 & 29.3 & 52.7 & 12.5 & 30.5 \\
2.5  & 59.8 & 16.9 & 36.8 & 60.7 & 18.7 & 39.5 \\
4    & 58.2 & 21.1 & 41.0 & 59.9 & 24.6 & 45.4 \\
4.5  & 62.7 & 24.1 & 45.3 & 64.2 & 27.7 & 49.1 \\
6.5  & 64.8 & 27.6 & 50.3 & 66.5 & 32.0 & 55.6 \\
8    & 64.6 & 29.0 & 51.9 & 66.6 & 34.4 & 58.3 \\
16   & 69.0 & 34.8 & 60.4 & 71.3 & 41.0 & 67.8 \\
\midrule
uncompressed & 76.0 & 47.0 & 73.8 & 77.6 & 52.5 & 78.4 \\
\bottomrule
\end{tabular}
\end{table*}

We also read the codes on video without changing anything. The encoder and the
codebooks are those of the main text, fitted on images only. We follow the
zero-shot protocol of Perception Encoder~\cite{bolya2025pe}, which samples 8
evenly spaced frames per clip. We code each frame on its own, average the 8
reconstructed embeddings and compare the result with the text embedding. At 2.5~bytes per frame a clip thus stores 20~bytes, against 12.3\,KB for its 8
uncompressed embeddings. We measure action recognition on
UCF101~\cite{soomro2012ucf101} and Kinetics-400~\cite{kay2017kinetics}, and
retrieval on the 1k-A split~\cite{yu2018jsfusion} of
MSR-VTT~\cite{xu2016msrvtt} (Table~\ref{tab:video}). At 2.5~bytes per frame, our
code keeps 76\% of the uncompressed accuracy on UCF101 and 68\% on
Kinetics-400. On both it is level with QINCo2 at 8~bytes per frame. On
text-to-video retrieval, our 6.5-byte code is slightly ahead of QINCo2 at
8~bytes (25.3\% against 24.9\%). These benchmarks can largely be solved from single frames, so they
measure whether a code keeps the scene and the kind of action, not motion.

\begin{table}[t]
\centering\small
\caption{\textbf{The image codes carry over to video frames.} Zero-shot
accuracy on UCF101 and Kinetics-400 (K400), and text-to-video (t2v) and
video-to-text (v2t) recall@1 on MSR-VTT (\%). Each clip is read from 8 frames,
each coded on its own with the codebooks of the main text and read by
reconstruction. Bytes are per frame. QINCo2 models are those of the main text,
one per size.}
\label{tab:video}
\setlength{\tabcolsep}{4pt}
\begin{tabular}{lrrrrr}
\toprule
frame code & bytes & UCF101 & K400 & t2v & v2t \\
\midrule
Nibble & 2.5 & 61.8 & 38.0 & 20.2 & 15.1 \\
Nibble & 4.5 & 65.0 & 41.5 & 22.8 & 18.9 \\
Nibble & 6.5 & 67.8 & 44.2 & 25.3 & 20.1 \\
QINCo2 & 2   & 33.1 & 14.1 & 10.1 & 6.3 \\
QINCo2 & 4   & 47.3 & 25.7 & 17.8 & 11.0 \\
QINCo2 & 8   & 62.1 & 38.9 & 24.9 & 15.7 \\
\midrule
uncompressed & 1536 & 81.8 & 55.6 & 33.4 & 29.5 \\
\bottomrule
\end{tabular}
\end{table}

\section{Wrong-Image Controls}
\label{app:controls}

Table~\ref{tab:controls} lists what every model scores when it is shown the
wrong image. It includes the 6-byte model of Figure~\ref{fig:understanding}.
On the right image, this model scores 43.9 on GQA, 49.3 on MMBench, 75.7 on
POPE, 27.7 on MMStar, 46.5 on SEED-Bench and 1091 on MME-P. On GQA, MMBench, MMStar and SEED-Bench, the controls of all models
lie within about 2 to 4 points of each other. On POPE they differ in F1, from 39.9 to
65.7, because the models differ in how often they answer yes to a wrong image.
In accuracy, all of them are at chance, between 51\% and 53\%. Measured in
accuracy, the 8-byte code keeps 79\% of the encoder's gain on POPE, against
67\% in F1. We report F1 throughout, which is the standard metric and here the
stricter one. The shares in Table~\ref{tab:vlmacc} are computed from unrounded
scores, so recomputing them from the two tables can move a share by one point.
MMStar has 1{,}500 questions and a small encoder gain, so its shares are
noisy, which explains the 106\% and $-7\%$ in that table. MME-P is the MME
perception score.

\begin{table*}[t]
\centering\small
\caption{\textbf{Shown the wrong image, all models fall to similar levels,
except on POPE.} Scores of the models of Table~\ref{tab:vlmacc} on the wrong image (POPE
is F1). The shares in Table~\ref{tab:vlmacc} subtract each model's own row.
---: not run.}
\label{tab:controls}
\setlength{\tabcolsep}{4pt}
\begin{tabular}{lrrrrrr}
\toprule
visual input & GQA & MMBench & POPE & MMStar & SEED & MME-P \\
\midrule
Nibble, 1.5 B & 34.2 & 24.4 & 54.8 & 24.0 & 33.7 & 688 \\
Nibble, 2 B   & 33.8 & 24.1 & 53.9 & 24.7 & 33.4 & 653 \\
Nibble, 2.5 B & 33.9 & 26.2 & 54.5 & 24.5 & 33.4 & 669 \\
Nibble, 4 B   & 33.7 & 24.6 & 50.8 & 23.5 & 33.5 & 686 \\
Nibble, 6 B   & 33.3 & 24.6 & 51.3 & 21.9 & 32.9 & 671 \\
Nibble, 8 B   & 33.2 & 24.8 & 50.5 & 23.6 & 32.8 & 673 \\
Nibble, 16 B  & 33.0 & 26.0 & 47.2 & 23.7 & 32.4 & 629 \\
uncompressed embedding & 33.1 & 25.7 & 46.6 & 24.9 & 33.3 & --- \\
encoder patch tokens & 32.7 & 26.2 & 39.9 & 23.2 & 33.1 & 587 \\
raw pixels & 35.2 & 22.1 & 65.7 & 25.7 & 34.2 & 680 \\
\bottomrule
\end{tabular}
\end{table*}

\section{Implementation Details}
\label{app:impl}

\paragraph{Codebooks.} We fit every codebook with the official implementation of
e-means~\cite{bessa2026emeans}, started from randomly drawn embeddings and run
for 5 passes over the data with the batch and step rules that its authors give
for 10 million points. Embeddings are
normalized to unit length once, before the first level. The exceptions are the
single codebooks of 8 and 12 bits (the latter is the 1.5-byte code), which are
fitted on the embeddings as they come from the encoder (matching our earlier Lloyd
setup for those single-level codes). Every later level is
fitted on the residuals in the same way. Our copy of CC12M contains 10.89 million
images; the 10 million embeddings are the first 10 million of them. For the comparison in
Table~\ref{tab:emeans}, Lloyd's algorithm runs for 25 iterations over the full
data, from the same kind of start. The $2^{20}$ level lies outside the range of
codebook sizes for which the e-means rules were derived, but e-means works there.
Unless a table or figure says otherwise, results come from one fit.

\paragraph{Heads.} Each head is a network of three linear layers with a
normalized input, a hidden width of 1{,}024, GELU activations and 256 outputs.
It has 2.1 million parameters. The 2-byte code has one head, 4.2\,MB as 16-bit
floats. The code of 2.5, 4.5 and 6.5~bytes has three, and the 16-byte code
eight. The head of level $l$ reads the sum of the codewords chosen up to level $l$.
To score a prefix of length $k$, we concatenate the first $k$ head outputs into a
$256k$-dimensional vector and normalize it to unit length. The text side has one
head of its own: a normalization, a linear layer of width 2{,}048, a GELU and a
$256L$-dimensional output (256 dimensions per level, 5.8 million parameters for
eight levels), whose first $256k$ dimensions are similarly L2-normalized to score
prefix $k$. A system needs the text head once, whatever the size of the
collection, so the memory totals of Figures~\ref{fig:memmatched}
and~\ref{fig:memory} count the image-side heads only. We train the heads with
both encoders frozen, for 3 epochs over all 10.89 million CC12M images at a batch
size of 2{,}048 (8{,}192 for the 1- and 1.5-byte codes).
The optimizer is AdamW with a learning rate of $10^{-3}$, weight decay 0.2,
a short warm-up and a cosine schedule. Each level is trained against a caption of its own. For every image
we sort its original caption and the synthetic captions of
DreamLIP~\cite{zheng2024dreamlip} by length and pick one per level, the
shortest for the first level and the most detailed for the last. Images
without synthetic captions use the original caption at every level, and the 1- and
1.5-byte codes use the original caption throughout. For the codes fitted with e-means,
we rebuilt the synthetic captions from the public DreamLIP release by matching
original captions, which covers 6.34 of the 10.89 million images. Heads for the
Lloyd codebooks, retrained on the rebuilt captions, reproduce the scores of the
original heads within 0.4 points. The Lloyd columns of Table~\ref{tab:emeans}
use these retrained heads. At 1.5~bytes they
use the original heads, whose training data, one caption per image, did not
need rebuilding. The loss is the SigLIP sigmoid loss
at every prefix, with equal weights, plus a distillation term of weight 1 applied
at every prefix (omitted for the 1-byte code). This
term is the cross-entropy (equivalent up to a constant to KL divergence) between
two distributions over the images of the batch: the similarities of the frozen
encoder, computed from the most detailed caption and the uncompressed image
embeddings, and those of the prefix code. Both use a temperature of 0.05.

\paragraph{Earlier fit.} The language models read an earlier fit of the codes
(Table~\ref{tab:vlmfit}). At 2, 4, 6, 8 and 16~bytes, its 16-bit codebooks were
fitted on the embeddings without the normalization step, and its heads were
trained on these codes at a batch size of 8{,}192. It consists of two codes, one of four levels for 2 to
8~bytes and one of eight levels for 16~bytes. At 2.5~bytes, the model reads the Lloyd codebook of $2^{20}$ entries, with the
first index chosen before the embedding is normalized, which changes 28\% of the
indices. At 1.5~bytes, it reads the Lloyd code of 12 bits, 1.0 point below the
final code in zero-shot accuracy. The 6-byte model of Figure~\ref{fig:understanding} reads three tokens of
the earlier fit and is trained like the other models. Each model is evaluated on the codes it was trained on. The
language models thus saw weaker codes than the final ones. At
6~bytes, which Table~\ref{tab:vlmfit} does not list, zero-shot accuracy is
56.1\% against 60.9\%, a gap of 4.8 points. We did not
retrain the language models on the final codes.

\paragraph{Language models.} We follow the two-stage training recipe of
LLaVA-1.5 (Stage~1 projector alignment on BLIP-558K captions; Stage~2 full
language-model and projector fine-tuning on Mix-665K without OCR-VQA), with
images of 224\,px. Both the Nibble codebooks and the readout heads remain frozen
throughout VLM training. We evaluate with lmms-eval and
use its prompts for DetailCaps and AMBER.

\begin{table}[t]
\centering\small
\caption{\textbf{The earlier Lloyd fit, which the language models read, is
weaker than the final codes.} ImageNet zero-shot accuracy and text-to-image recall@1 (\%)
on COCO-5k and Flickr-1k, read with heads in the protocol of the main text.}
\label{tab:vlmfit}
\setlength{\tabcolsep}{4pt}
\begin{tabular}{rrrrrrr}
\toprule
 & \multicolumn{3}{c}{earlier fit} & \multicolumn{3}{c}{final code (e-means)} \\
\cmidrule(lr){2-4}\cmidrule(lr){5-7}
bytes & zero-shot & COCO & Flickr & zero-shot & COCO & Flickr \\
\midrule
2   & 48.9 & 11.1 & 30.7 & 52.1 & 12.3 & 30.6 \\
2.5 & 58.0 & 16.2 & 34.0 & 59.5 & 18.0 & 37.8 \\
4   & 53.8 & 23.0 & 43.9 & 57.7 & 25.1 & 46.1 \\
8   & 58.2 & 28.7 & 51.5 & 62.9 & 33.3 & 56.8 \\
16  & 62.5 & 34.4 & 59.6 & 66.7 & 38.6 & 63.7 \\
\bottomrule
\end{tabular}
\end{table}

\paragraph{Collection-size experiment.} In the left panel of Figure~\ref{fig:edge}, each point is the mean over 10
random draws of the classes (all classes at 1{,}000), and images are embedded with the resize of the
stored CC12M features, so the uncompressed embedding reaches 75.6\%.
In the right panel, the distractors are CC12M images
taken from the end of the set. About the first million (0.89 million) are images
the codebooks were not fitted on (though the readout heads were trained on all
10.89 million images), and the larger galleries mostly add images from the fitting set. Images
with identical codes are scored by their expected rank under random
tie-breaking. Queries are the first caption of each COCO image, and the COCO
images are embedded with the same resize as the stored CC12M features. The
shares at 5{,}000 images therefore differ by up to about 2 points from those of the
main text.

\begin{figure*}[t]
\centering
\includegraphics[width=\linewidth]{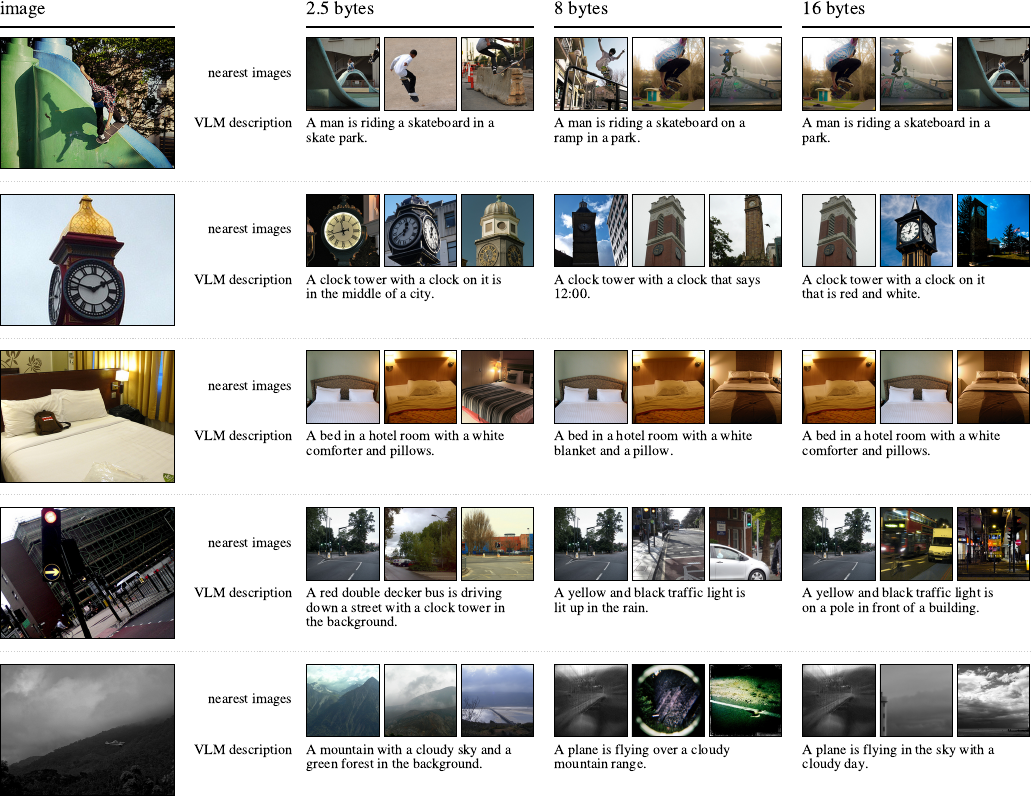}
\caption{\textbf{More examples.} The first five of the 17 remaining images, in
the layout of Figure~\ref{fig:teaser}. Scenes with one main object are described correctly
from 2.5~bytes on. Other content needs more bytes: the traffic light is described as a bus at
2.5~bytes, and the plane over the mountain appears at 8~bytes. Details can
be wrong at any size: the clock does not show 12:00.}
\label{fig:storya}
\end{figure*}

\paragraph{Timing and hardware.} On one RTX 4090, coding an image as 2.5~bytes takes 157\,$\mu$s,
against 395\,$\mu$s for the encoder. On the same GPU, e-means fits one $2^{16}$ level on 10 million embeddings
in about a minute and the $2^{20}$ level in 13 minutes. Lloyd's algorithm
takes 10 to 15 minutes for a $2^{16}$ level and 4.6 hours for the $2^{20}$ level.
We measured the GPU scan on one GH200 (with prefix deduplication performed offline
before timing), and the CPU scan of 2.5-byte codes on one 48-core server over
10.55 million codes (1.055 million codes tiled ten times, 546k unique indices,
stored as 32-bit integers in RAM), from which the under-5-second billion-image
pass is linearly extrapolated; \texttt{topk(100)} accounts for 84\% of that
runtime. The CPU scan reads a precomputed table of head outputs, one per
first-level index in use (at most 0.54\,GB in fp16). For 2.5-byte search at query
time, this table replaces the 1.6\,GB 768-dimensional codebook in RAM (the
codebook is needed only at ingestion or to decode deeper levels).

\section{More Examples}
\label{app:examples}

Figure~\ref{fig:teaser} shows three of 20 COCO validation images that we drew at
random with a fixed seed. We picked these three by hand. Figure~\ref{fig:storya} shows the first five of the
other 17, in the order drawn and in the same layout. The gallery holds the ImageNet and the COCO
validation images, without the query itself. Query image and gallery are both coded at the stated size and read through
the trained heads. The
descriptions come from the VLMs, which read codes fitted with Lloyd's algorithm
(Appendix~\ref{app:impl}).

\end{document}